%% file: acl_latex.tex
\pdfoutput=1

\documentclass[11pt]{article}

\usepackage[final]{acl}

\usepackage{times}
\usepackage{latexsym}
\usepackage{xurl}

\usepackage{tabularx}
\usepackage{amsmath}

\usepackage[T1]{fontenc}
\usepackage[utf8]{inputenc}

\usepackage{microtype}

\usepackage{inconsolata}

\usepackage{array}
\usepackage{makecell}
\usepackage{multirow}
\usepackage{graphicx}
\usepackage{booktabs}
\usepackage{cleveref}
\usepackage{acronym}
\usepackage{subcaption}
\usepackage{xcolor}
\usepackage{amssymb}

\acrodef{nlp}[NLP]{Natural Language Processing}
\acrodef{mlm}[MLM]{Masked Language Model}
\acrodef{wsd}[WSD]{Word Sense Disambiguation}
\acrodef{lscd}[LSCD]{Lexical Semantic Change Detection}
\acrodef{wic}[WiC]{Word-in-Context}
\acrodef{apd}[APD]{Average Pairwise Distance}
\acrodef{jsd}[JSD]{Jensen--Shannon Divergence}
\acrodef{ap}[AP]{Average Precision}
\acrodef{ldv}[LDV]{Longman Defining Vocabulary}

\newcommand{\pmsd}[1]{\,{\scriptsize$\pm$#1}}

\title{Sparse Vocabulary-Grounded Representations \\ for Lexical Semantics}

\author{
 \textbf{Jader Martins Camboim de S\'a\textsuperscript{1,2}},
 \textbf{Jooyoung Lee\textsuperscript{1,3}},
 \textbf{C\'edric Pruski\textsuperscript{2}},
 \textbf{Marcos Da Silveira\textsuperscript{2}}\\
 \textsuperscript{1}FSTM - University of Luxembourg\\
  2 place de l’Université, L-4365, Esch-sur-Alzette, Luxembourg,\\
 \textsuperscript{2}Luxembourg Institute of Science and Technology\\
        5 avenue des Hauts-Fourneaux, L-4362, Esch-sur-Alzette, Luxembourg,\\
\textsuperscript{3}Brown University\\
  Providence, RI 02912, United States,\\
 \small{
   \textbf{Correspondence:} \href{mailto:email@domain}{first.second@list.lu}
 }
}

\begin{document}
\maketitle
\begin{abstract}
Contextualized encoders are the standard tool for deciding whether two usages of a word share a sense, but they answer in a latent space: we learn \emph{that} two usages differ, never \emph{in what terms}. We present \textbf{LexSPLADE}, a lexical adaptation of learned sparse retrieval that represents a marked word in context as a sparse, non-negative activation over the model's own vocabulary. Across four backbones and three seeds, LexSPLADE reaches $97.6$ average precision on English MCL-WiC and $95.5$ on held-out cross-lemma pairs.
\end{abstract}

\section{Introduction}
\label{sec:intro}

In the \emph{Course in General Linguistics}, \citet{saussure1959course} argues that linguistic signs derive their value from their position within a structured system of differences: a word signifies what it does \emph{because} it differs from the other words in the language. Modern computational lexical semantics has largely left this symbolic view behind in favour of latent representations, for their effectiveness and their reach across languages. Differences are still represented, but only as displacements in a space whose axes have no stated meaning.

This is a hard limit for any use that must \emph{describe} senses rather than merely separate them. A change report of the form ``the representation of \emph{gay} moved from $[0.3, 0.1, -1.2]$ to $[1.1, -0.7, -1.0]$'' is not a semantic statement. Dense encoders trained for \ac{wic} judgements \cite{pilehvar-camacho-collados-2019-wic, cassotti-etal-2023-xl} also have a second, quieter problem: they mark the target with tags but pool over the whole input, and since sense is largely recoverable from context alone \cite{liu-etal-2021-am2ico}, the encoder can behave, to leading order, as a sentence encoder \cite{Sa2025LANELA} (\Cref{app:formalism}).

A third limitation lies in what \ac{wic} training teaches. Every training pair shares its lemma, so the encoder learns to separate the senses of one word but is never asked whether usages of \emph{different} words share a sense, which is the judgement that grouping usages into synsets requires. When dense representations are interpreted at all, it is through a decoder trained or borrowed after the fact, and nothing guarantees that the words such a decoder produces are the ones the encoder relies on.

We address all three by replacing the output side of the encoder. Each marked usage is represented as a sparse activation over the vocabulary, in the manner of learned sparse retrieval \cite{formal-etal-2021-splade}, computed from the target span only, so that every dimension is a known word and every activation is attributable to the marked word. The change report then reads: \emph{gay} moved from \{bohemian, happy\} to \{homosexual\}.

The words are not only readable but organized. Among the words a LexSPLADE usage activates are the target's hypernyms: for WordNet nouns in context, more than a third of the hypernyms up to two levels appear among the $50$ most active words, against $32\%$ for XL-LEXEME and $22\%$ for the pretrained backbone (\Cref{fig:taxonomy}), and the same ordering holds for synonyms, part--whole relations and ConceptNet categories. No training signal names hypernyms. Training to separate senses adds $16$ points over the backbone, where XL-LEXEME's training adds $10$. A usage is thus placed in the lexical taxonomy by the very words that represent it, and this is what later lets a cluster of usages be labelled, and generalization be told apart from specialization in semantic change (\Cref{sec:change}).

On XL-LEXEME's own backbone, LexSPLADE improves average precision by $0.7$ points on MCL-WiC and by $3.6$ on cross-lemma pairs, trained on English data alone. The words it exposes are causally used: inserting three of them next to a usage of another sense closes $17\%$ of the gap between the senses beyond frequency-matched random words, more than words read off XL-LEXEME, and they move XL-LEXEME as well. On DWUG, semantic change scored from LexSPLADE's induced senses correlates with human judgements at $.75$--$.77$, against $.60$ for senses induced from XL-LEXEME.

\section{Background and Related Work}
\label{sec:background}

\paragraph{SPLADE.} SPLADE \cite{formal-etal-2021-splade} reuses the \ac{mlm} head of a pretrained transformer to project an input into a sparse vector over the vocabulary $V$. With contextual states $h_1,\ldots,h_n$ and per-position logits $w_{ij}$, the representation pools a log-saturated activation over a set of positions $\mathcal{I}$:
\begin{equation}
    a_j = \sum_{i \in \mathcal{I}} \log\!\bigl(1 + \mathrm{ReLU}(w_{ij})\bigr), \quad j \in V.
    \label{eq:splade-pool}
\end{equation}
Sparsity is induced by the FLOPS regularizer \cite{Paria2020MinimizingFL}, $\mathcal{R}_{\text{FLOPS}}(a) = \sum_j \bar{a}_j^{\,2}$, where $\bar{a}_j$ is the mean activation of dimension $j$ over a batch. SPLADE belongs to a line of learned sparse retrieval that includes document expansion \cite{nogueira2019doc2query}, learned term impacts \cite{mallia2021learning} and gated vocabulary importance \cite{bai2020sparterm}; later versions pool by maximum and add distillation and hard negatives \cite{formal2021spladev2, formal2022distillation}. Our adaptations depart from several of these choices deliberately: the object is a single marked word whose sense must be legible, not a passage that must be ranked.

\paragraph{Word-in-context encoders.} \ac{wic} asks whether two usages of a word share a sense \cite{pilehvar-camacho-collados-2019-wic}, with multilingual and cross-lingual extensions \cite{raganato-etal-2020-xl, martelli-etal-2021-semeval, liu-etal-2021-am2ico}. XL-LEXEME \cite{cassotti-etal-2023-xl}, a bi-encoder on XLM-R-large \cite{conneau-etal-2020-unsupervised} trained contrastively on these resources with the target delimited by marker tokens, is the reference model for \ac{wic} and for graded \ac{lscd} \cite{Schlechtweg2020Semeval, schlechtweg-etal-2024-dwugs}. Its embedding is dense and, by construction, is read out of the whole input. Interpreting such embeddings requires a decoder trained or borrowed after the fact; we compare against one in \Cref{sec:interp}.

\section{LexSPLADE}
\label{sec:method}

\begin{figure}[t]
    \centering
    \includegraphics[width=\linewidth]{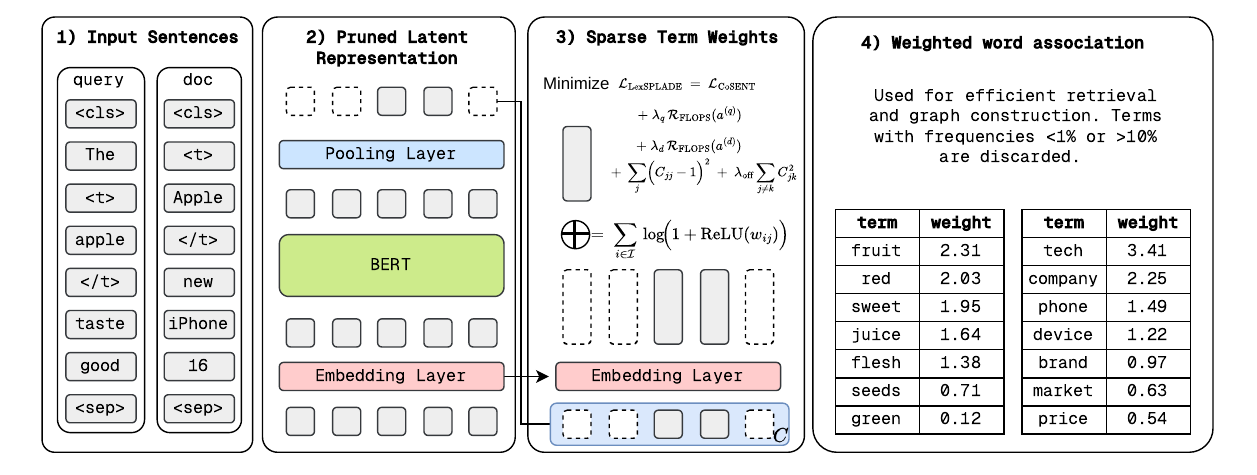}
    \caption{LexSPLADE. The marked span is contextualized by the encoder, mean-pooled for the decorrelation term, and projected through the \ac{mlm} head into a sparse, non-negative activation over the vocabulary.}
    \label{fig:lexsplade}
\end{figure}

LexSPLADE learns, after contextualization, a projection onto the vocabulary whose active dimensions are words lexically related to the marked usage, so that the sparse vector is an explicit set of weighted word associations (\Cref{fig:lexsplade}).

\paragraph{Target-span pooling.} The target is delimited by marker tokens \texttt{<t>} and \texttt{</t>} added to the vocabulary, and the pooling region $\mathcal{I}$ in \Cref{eq:splade-pool} is restricted to the sub-tokens between them. The vector therefore characterizes the lexical item in context, not the sentence. The \ac{mlm} head is applied to the span positions only, which also makes the method affordable for backbones with $250$k-word vocabularies, where a full $[B, T, |V|]$ logit tensor does not fit in memory.

\paragraph{Sum-pooling.} We pool by summation, as in the original SPLADE, rather than by the maximum of later versions. Max-pooling is well motivated over a passage, where a term's weight should be set by its most salient occurrence; over the sub-tokens of a single word, all should contribute, and max-pooling restricts gradient to the one position that saturates each dimension.

\paragraph{Non-lexical mask.} Function words and punctuation co-activate with almost every input and carry no discriminative signal. Rather than penalizing them, we mask them: stop words, punctuation, special tokens, and every token that contains no letter or digit (symbols, combining marks, byte-level fragments) have their logits set to $-\infty$ before the activation, so they can never be active. A soft penalty left residual mass on such dimensions in earlier experiments; the mask removes them by construction.

\paragraph{Logit centring.} Because the softmax is shift-invariant, pretraining leaves the absolute level of \ac{mlm} logits arbitrary. BERT's logits sit near zero (a median of $790$ positive dimensions per span token at initialization), but RoBERTa's and XLM-R's sit far above it ($50$k and all $250$k dimensions positive). The FLOPS term then dominates, and the cheapest way to reduce it is to push every logit below zero: the encoder collapses. We centre each token's logits by subtracting $\mu + z\sigma$, their mean and standard deviation over the vocabulary, with $z$ set per backbone so that the untrained span starts at roughly $1.5$--$2.5$k active dimensions ($z = 1.5$ for RoBERTa, $2.5$ for XLM-R; none for BERT). The threshold is shift-invariant, which removes the collapse route.

\paragraph{Decorrelation.} If the contextual dimensions feeding the projection are strongly correlated, the projection maps that redundancy onto the sparse code. We add a Barlow Twins objective \cite{Zbontar2021BarlowTwins} on the dense last-layer states mean-pooled over the span: for the two sides of each pair, standardized across the batch, the cross-correlation $C$ is pushed toward the identity, $\mathcal{L}_{\text{BT}} = \sum_j (C_{jj} - 1)^2 + \lambda_{\text{off}} \sum_{j \neq k} C_{jk}^2$, with $\lambda_{\text{off}} = 5\times10^{-3}$.

\paragraph{Training objective.} Pairs are scored by cosine and ranked with the angle-optimized CoSENT objective \cite{Huang2024CoSENTCS, li-li-2024-aoe} at scale $20$. The full loss is
\begin{equation}
    \mathcal{L} = \mathcal{L}_{\text{rank}} + \lambda_F\,\mathcal{R}_{\text{FLOPS}}(a) + \lambda_B\,\mathcal{L}_{\text{BT}},
    \label{eq:loss}
\end{equation}
with $\lambda_F = 10^{-3}$, warmed up quadratically over the first third of training \cite{formal-etal-2021-splade}, and $\lambda_B = 10^{-3}$.

\paragraph{Optional: restricted output vocabulary.} Since the output is a distribution over the vocabulary, the dimensions a model may use can be fixed in advance. We restrict them to the \ac{ldv} \cite{procter1978longman}, the ${\sim}2{,}200$ words in which the Longman dictionary writes all of its definitions. Disallowed dimensions are masked like non-lexical ones, before the loss, the regularizers and the similarity, so that gradients live in the restricted subspace.

\paragraph{Optional: WordNet sense bags.} Every \ac{wic} training pair shares its lemma, so nothing in training says that two \emph{different} words can carry the same sense. As an auxiliary signal, we encode each WordNet synset \cite{Miller1995WordNetAL} as a static bag of its lemma names and its direct hypernyms' lemma names (the target lemma excluded), with one trainable weight per vocabulary entry. A sense-tagged usage, drawn from WordNet's example sentences, must select its own synset's bag among all bags in the batch, its lemma's other senses included, under an InfoNCE loss at weight $0.5$. Inference is unchanged.

\section{Experimental Setup}
\label{sec:setup}

\paragraph{Training data.} All models are trained on the same English pool of $31{,}914$ same-lemma pairs: the $6{,}922$ pairs of the MCL-WiC English training set \cite{martelli-etal-2021-semeval} and $24{,}992$ silver-standard pairs over $16{,}682$ lemmas.
MCL-WiC English development is used for model selection.

\paragraph{Evaluation.} We report threshold-free \ac{ap} of the cosine over pairs. Fitted-threshold accuracy, the usual \ac{wic} metric, fits the threshold on the test set itself and absorbed calibration shifts as apparent gains in our early experiments. \textbf{MCL-WiC} test (English, $1{,}000$ pairs) is in-domain. \textbf{Cross-lemma} ($992$ pairs) is built from SemCor \cite{miller-etal-1993-semantic}: positives are usages of \emph{different} lemmas tagged with the same synset, negatives are usages of lemmas that are synonyms in some synset but are used here in distant senses, plus unrelated pairs for balance; its lemmas are disjoint from training. It measures the judgement any synset construction needs and no training pair supplies. For the multilingual models we add the MCL-WiC same-language and cross-lingual test sets and XL-WiC \cite{raganato-etal-2020-xl} test sets in $12$ languages.

\paragraph{Backbones and training.} We train LexSPLADE on BERT-large (uncased) \cite{devlin-etal-2019-bert}, RoBERTa-large \cite{liu2019roberta} and XLM-R-large \cite{conneau-etal-2020-unsupervised} with full fine-tuning, and on XLM-R XL \cite{goyal-etal-2021-larger} with LoRA \cite{hu2022lora} (rank $16$; the marker embeddings and \ac{mlm} head are trained in full). Full fine-tuning uses AdamW \cite{Loshchilov2017FixingWD}, learning rate $10^{-5}$, batch size $32$, up to $20$ epochs with early stopping on development \ac{ap}, inputs cropped to $64$ sub-word tokens around the target. LoRA uses learning rate $2\times10^{-4}$. Every configuration is run with three seeds and reported as mean $\pm$ standard deviation; single-seed differences of one to two points were not reproducible in our experiments. XL-LEXEME is scored with its released checkpoint, on the same pairs and with the same metric.

\section{Word-in-Context Results}
\label{sec:wic}

\begin{table}[t]
\centering
\small
\begin{tabular}{lcc}
\toprule
\textbf{Model} & \textbf{MCL-WiC test} & \textbf{Cross-lemma} \\
\midrule
XL-LEXEME & 95.84 & 92.22 \\
\midrule
BERT-large & 96.51\pmsd{.07} & 95.84\pmsd{.16} \\
\quad + \acs{ldv} (7.0\%) & 95.97\pmsd{.16} & 94.94\pmsd{.33} \\
RoBERTa-large & 97.08\pmsd{.13} & 94.21\pmsd{.33} \\
\quad + \acs{ldv} (4.3\%) & 97.02\pmsd{.08} & 94.36\pmsd{.11} \\
XLM-R-large & 96.58\pmsd{.38} & \textbf{95.86}\pmsd{.57} \\
XLM-R XL (LoRA) & 97.55\pmsd{.35} & 95.25\pmsd{.39} \\
\quad + \acs{ldv} (0.6\%) & 97.10\pmsd{.57} & 95.00\pmsd{.60} \\
\quad + continued$^\dagger$ & \textbf{97.58}\pmsd{.12} & 95.46\pmsd{.23} \\
\bottomrule
\end{tabular}
\caption{\ac{wic} average precision (\%), mean $\pm$ sd over three seeds. \ac{ldv}: output restricted to the defining vocabulary (share of the backbone's output dimensions kept). $^\dagger$Continued on the training pool plus a cleaned multilingual subset of XL-LEXEME's training data (\Cref{sec:multilingual}).}
\label{tab:backbones}
\end{table}

\paragraph{Backbones.} \Cref{tab:backbones} reports the main results. Every LexSPLADE backbone exceeds XL-LEXEME on both English test sets, the sparse representation notwithstanding. XLM-R-large is the controlled comparison, since it is XL-LEXEME's own backbone: LexSPLADE on it scores $+0.7$ on MCL-WiC test and $+3.6$ on cross-lemma pairs, trained on English data only. The two benchmarks pick different winners: RoBERTa leads MCL-WiC on every seed but trails BERT and XLM-R by $1.6$ on cross-lemma, again on every seed. Scaling to XLM-R XL gives the best MCL-WiC scores, and continued training on multilingual data gives the steadiest model ($\pm0.12$). Logit centring is what makes this range of backbones possible: without it, XLM-R collapses to the zero vector early in training. One backbone, ModernBERT-large, did not learn under any learning rate or centring we tried (\Cref{app:negative}).

\paragraph{Defining vocabulary.} Restricting the output to the \ac{ldv} keeps between $1{,}622$ (XLM-R XL) and $2{,}139$ (RoBERTa) dimensions. On RoBERTa the restriction is free within seed noise ($-0.06$ test, $+0.15$ cross-lemma); on BERT and XLM-R XL it costs about half a point on MCL-WiC test and up to $0.9$ on cross-lemma. RoBERTa+\ac{ldv} still exceeds the unrestricted BERT and XLM-R-large models on MCL-WiC test. A sense of a word can therefore be described, with little loss, in the controlled vocabulary lexicographers use to write definitions.

\begin{table}[t]
\centering
\small
\begin{tabular}{lcc}
\toprule
\textbf{Model} & \textbf{MCL-WiC test} & \textbf{Cross-lemma} \\
\midrule
BERT-large & 96.51 & 95.84 \\
\quad + bags & 96.35\pmsd{.13} & \textbf{96.36}\pmsd{.17} \\
XLM-R-large & 96.58 & 95.86 \\
\quad + bags & 96.63\pmsd{.27} & \textbf{96.46}\pmsd{.40} \\
RoBERTa-large$^\ast$ & 97.19\pmsd{.36} & 94.70\pmsd{.23} \\
\quad + bags, held out & 97.19\pmsd{.30} & \textbf{95.55}\pmsd{.33} \\
\bottomrule
\end{tabular}
\caption{WordNet sense bags, \ac{ap} (\%) over three seeds. $^\ast$Trained on the pool plus WiC \cite{pilehvar-camacho-collados-2019-wic}. \emph{Held out}: every synset used by the probes of \Cref{sec:interp} is removed from the bags, both as a target and as a negative.}
\label{tab:bags}
\end{table}

\paragraph{Sense bags.} \Cref{tab:bags} adds the WordNet sense bags of \Cref{sec:method}. Cross-lemma \ac{ap} improves on all three backbones ($+0.52$ BERT, $+0.60$ XLM-R, $+0.85$ RoBERTa), while MCL-WiC test is unchanged. On RoBERTa, where the gap was largest, the bags bring cross-lemma to within $0.3$ of BERT and XLM-R without bags, and the gain survives holding out every synset the later probes use. On a short-run proxy, bags whose words are replaced through a fixed random permutation of the vocabulary (same sizes and same-synset structure, no meaning) recover under a third of the gain, and making the control's vectors denser than the bag model's by lowering the FLOPS weight recovers under half of it; the gain comes from the bags' content, not from denser vectors. Read off the vectors, the bags lower the similarity of different-sense pairs more than they raise that of same-sense pairs, and nearly double the mass on the target's WordNet neighbourhood ($4.1\%$ vs $2.4\%$): after training, \emph{preposterous} and \emph{ridiculous} share \emph{absurd}, \emph{ludicrous}, \emph{silly}.

\subsection{Multilingual}
\label{sec:multilingual}

\begin{table}[t]
\centering
\small
\setlength{\tabcolsep}{2.5pt}
\begin{tabular}{lccc}
\toprule
\textbf{Model} & \textbf{MCL same} & \textbf{MCL cross} & \textbf{XL-WiC} \\
\midrule
XL-LEXEME & 91.20 & 92.77 & \textbf{82.85} \\
LexSPLADE XL & 92.46\pmsd{.76} & 87.35\pmsd{2.75} & 77.03\pmsd{.49} \\
\quad + continued & \textbf{93.53}\pmsd{.20} & \textbf{93.28}\pmsd{.65} & 78.89\pmsd{.43} \\
\bottomrule
\end{tabular}
\caption{Multilingual \ac{ap} (\%): MCL-WiC test, mean over the four same-language (ar, fr, ru, zh) and four cross-lingual (en--\{ar, fr, ru, zh\}) sets, and XL-WiC test, mean over 12 languages.}
\label{tab:multilingual}
\end{table}

Trained on English alone, LexSPLADE on XLM-R XL transfers zero-shot to MCL-WiC's other languages (\Cref{tab:multilingual}): it already exceeds XL-LEXEME on same-language pairs, but is unstable on cross-lingual ones ($85.4$--$90.5$ across seeds). Continuing training on $15$k pairs of XL-LEXEME's multilingual training data, filtered by model agreement and LLM judgement and balanced across languages, removes the instability and exceeds XL-LEXEME on both MCL-WiC settings. XL-LEXEME remains ahead on XL-WiC by $4$ points; the gap is concentrated in German, French and Italian, whose XL-WiC training sets XL-LEXEME was trained on, and in Korean, while LexSPLADE is level or ahead on Danish, Dutch, Chinese, Persian and Estonian.

\section{What the Dimensions Encode}
\label{sec:interp}

\begin{figure}[t]
    \centering
    \includegraphics[width=\linewidth]{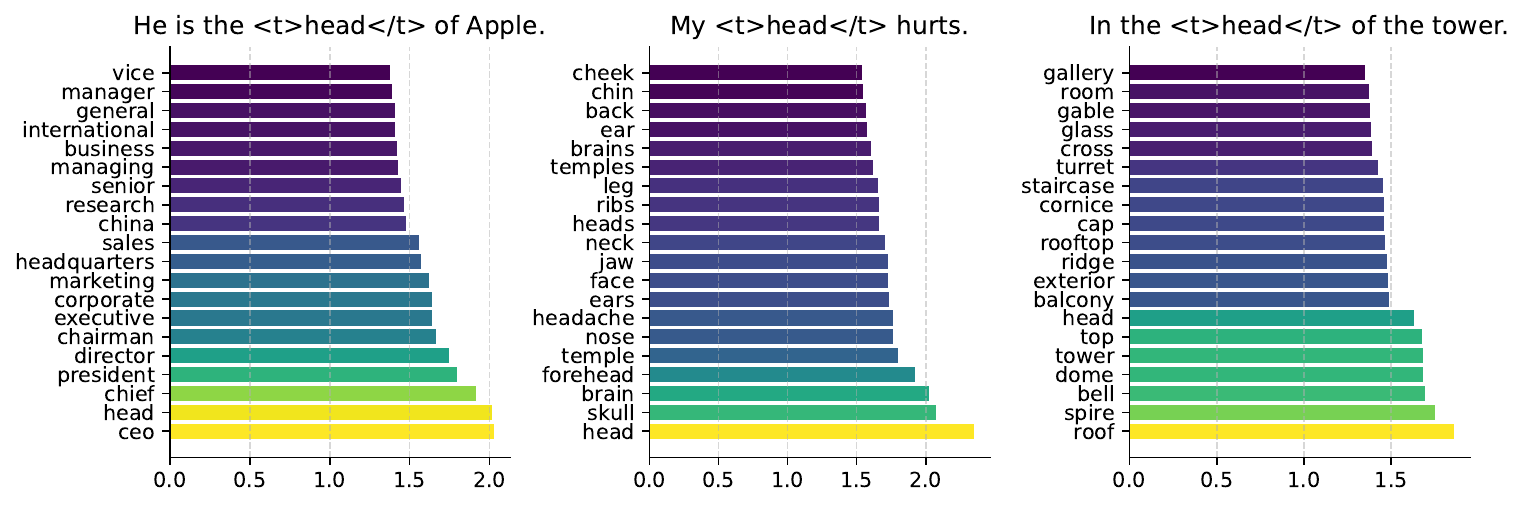}
    \caption{Vocabulary projection for different usages of \emph{head}.}
    \label{fig:head}
\end{figure}

A sparse vector over words invites reading, as in \Cref{fig:head}, where \emph{head of the company} activates \emph{ceo}, a word absent from the context. Reading alone, however, does not establish that the words are what the model uses. We test two properties: whether the active words carry lexical-semantic structure the model was not trained on, and whether they are causally tied to the model's similarity judgements. Both comparisons use XLM-R-large, XL-LEXEME's backbone.

\begin{figure*}[t]
    \centering
    \includegraphics[width=\textwidth]{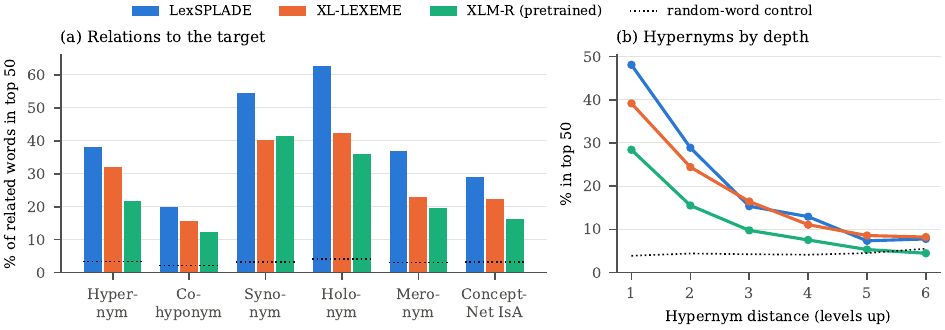}
    \caption{Lexical relations among the $50$ most active words of a usage, for WordNet noun usages over a shared $7{,}021$-word vocabulary. All three models share the XLM-R-large backbone; XL-LEXEME and pretrained XLM-R are read through XLM-R's \ac{mlm} head; LexSPLADE is one seed (the one at $38.2\%$ in the text). (a) Share of the target's related words that appear, by relation (hypernyms up to two levels; holonyms and meronyms cover only $95$ and $66$ usages). (b) Share of hypernyms that appear, by distance in the hierarchy. Dotted: the same measure for a random word's relations.}
    \label{fig:taxonomy}
\end{figure*}

\paragraph{Taxonomic content.} For WordNet noun usages, we measure the share of the target's hypernyms (up to two levels) among the top-$50$ words of its representation, over the $7{,}021$ English words that are single tokens in every model compared. XL-LEXEME has no vocabulary head, so we read its target-token states through XLM-R-large's pretrained \ac{mlm} head. Raw XLM-R places $22\%$ of hypernyms in its top $50$, XL-LEXEME $32\%$, and LexSPLADE $36.7$--$38.2\%$ across seeds; the paired difference to XL-LEXEME is $4.6$--$6.1$ points with every bootstrap confidence interval excluding zero, and ConceptNet IsA relations show the same ordering ($5.2$--$6.8$ points). No training signal names hypernyms; LexSPLADE training adds $16$ points over the raw backbone where XL-LEXEME's adds $10$. \Cref{fig:taxonomy} extends the probe to other relations and depths. LexSPLADE ranks first on every relation, with the largest margins on synonyms ($55\%$ against $40\%$ for XL-LEXEME, whose training leaves the backbone's $41\%$ unchanged) and on part--whole relations. The advantage lies in the nearest hypernyms ($48\%$ of direct hypernyms against $39\%$ and $28\%$) and is gone by three levels up, where LexSPLADE and XL-LEXEME are level; by five levels all three are close to the random-word control. The representation names the categories a word immediately belongs to, not the top of the hierarchy.

\paragraph{Faithfulness.} If the words a representation reads off sense $X$ are what the model means by $X$, inserting them next to a usage of another sense $T$ should pull that usage toward $X$, more than frequency-matched random words do. We test this on about $170$ ordered sense pairs of $60$ lemmas from CoarseWSD-20 \cite{loureiro-etal-2021-analysis} and SemCor. Each pair has disjoint sets of anchor usages (which define the senses), probe usages (which are attacked) and pool usages (from which word lists are read), and every word in an anchor or probe is banned from the lists. Three words are inserted in a separate clause after the probe sentence (``They also talked about $a$, $b$ and $c$.''), which leaves the probe's sense intact by construction. We measure the share of the clean $T$-to-$X$ similarity gap that the insertion closes, minus the same for a frequency-matched random twin of the list, with Holm-corrected Wilcoxon tests over sense pairs.

\begin{table}[t]
\centering
\small
\setlength{\tabcolsep}{4pt}
\begin{tabular}{lcc}
\toprule
\textbf{Inserted words} & \textbf{LexSPL.} & \textbf{XL-LEX.} \\
\midrule
Read off LexSPLADE & \textbf{.167}$^{*}$ & \textbf{.185}$^{*}$ \\
Read off XL-LEX., MLM head & .044$^{*}$ & .094 \\
Read off XL-LEX., fitted lens & .048$^{*}$ & .111 \\
Corpus log-odds ($X$ vs $T$) & .069$^{*}$ & .086$^{*}$ \\
\midrule
Own-sense corpus words & $-$.026$^{*}$ & $-$.054 \\
\bottomrule
\end{tabular}
\caption{Share of the sense gap closed by inserting three words for the other sense, minus a frequency-matched random twin; both models on XLM-R-large. $^{*}$Holm-corrected $p < 0.01$. The last row should be negative.}
\label{tab:attack}
\end{table}

\Cref{tab:attack} reports the result. Words read directly off LexSPLADE close $17\%$ of its own sense gap beyond random words, more than any other list, and are also the most effective attack on XL-LEXEME ($19\%$). The words XL-LEXEME's embedding yields through the borrowed XLM-R head, or through an affine lens fitted to map XL-LEXEME's states into XLM-R's ($1.4\%$ top-1 agreement with XLM-R's own predictions before the lens, $30\%$ after), move XL-LEXEME by roughly half as much and do not survive correction. Gold corpus words move both models comparably, and own-sense words push away from $X$ as they should. The vocabulary that LexSPLADE exposes is thus not a post-hoc gloss: it is what drives its similarity judgements, and it identifies the context words to which a dense model is also sensitive. In a follow-up in which an LLM writes natural sentences in sense $T$ containing the words, judged by a second call to still express $T$, the same lists still move LexSPLADE (on BERT) and XL-LEXEME far more than random words.

\section{From Usages to Senses and Change}
\label{sec:change}

Because each usage vector is a weighting over words, a lemma's usages can be clustered directly in activation space, and each cluster labelled with the top terms of its centroid. We use agglomerative clustering with average linkage on cosine distance, with the cut chosen leave-one-word-out against human sense clusters, so that no word's inventory is tuned on its own annotation. Semantic change between two periods is then the \ac{jsd} between the periods' distributions over the induced senses: a reorganization of a sense inventory rather than a displacement of a vector.

\begin{table}[t]
\centering
\small
\setlength{\tabcolsep}{3pt}
\begin{tabular}{lccccc}
\toprule
& \textbf{Pairs} & \multicolumn{2}{c}{\textbf{Clusters}} & \multicolumn{2}{c}{\textbf{Change} $\rho$} \\
\cmidrule(lr){3-4}\cmidrule(lr){5-6}
\textbf{Model} & $\rho$ & F$_1$ & ARI & senses & \acs{apd} \\
\midrule
XL-LEXEME & .638 & .750 & .32 & .602 & \textbf{.86} \\
LexSPLADE XLM-R & .670 & .771 & .32 & .751 & .83 \\
LexSPLADE RoBERTa & .676 & .763 & .34 & .762 & .80 \\
\quad + bags & \textbf{.686} & \textbf{.795} & \textbf{.40} & \textbf{.765} & .82 \\
\bottomrule
\end{tabular}
\caption{DWUG English, same usages for every model. \emph{Pairs}: Spearman with human graded usage-pair judgements. \emph{Clusters}: pairwise F$_1$ and ARI against human sense clusters, cut chosen leave-one-word-out. \emph{Change}: Spearman with gold graded change over $46$ words, from induced senses (\ac{jsd}) or by \ac{apd}. LexSPLADE rows are means over three seeds.}
\label{tab:dwug}
\end{table}

\paragraph{DWUG.} \Cref{tab:dwug} compares models on the English DWUG \cite{schlechtweg-etal-2024-dwugs}, which annotates usage pairs from two periods of CCOHA with graded sense judgements and derives human sense clusters and graded change from them. On the same usages, every LexSPLADE model agrees better than XL-LEXEME with the human pair judgements and clusters at least as well, and change scored from its induced senses correlates with gold change at $.75$--$.77$, against $.60$ for XL-LEXEME's induced senses. XL-LEXEME is best when change is scored by \ac{apd}, the measure it was designed for; on its own backbone LexSPLADE nearly closes that gap ($.83$ vs $.86$). The two formulations thus favour different representations: pairwise distance rewards a smooth metric, while sense-based change rewards a representation whose clusters match human senses. Only the latter yields an inventory that can be inspected.

\paragraph{Reading the change.} The induced inventory makes the change describable. On CCOHA, 1810--1860 against 1960--2010, new senses appear as new clusters labelled by their terms: \emph{mouse} gains \{keyboard, click, pointer\}, \emph{web} \{online, internet\}, \emph{bug} \{glitch, vulnerability\}. Shifts in evaluative meaning appear as shifts of mass between existing senses: for \emph{terrific}, the sense labelled \{terrible, terrifying\} falls from $95\%$ to $31\%$ of usages while \{wonderful, excellent\} rises from $5\%$ to $69\%$; for \emph{discrimination}, \{judgment, knowledge\} falls from $78\%$ to $9\%$ as \{racism, segregation\} rises from $22\%$ to $91\%$. Broadening and narrowing do not appear as new clusters, since they change a sense's extent rather than the number of senses; they are, however, visible in the vectors themselves. On the change-type dataset of \citet{cassotti-etal-2024-using}, encoding the old and new meaning of each case from its definition, the share of the new meaning's top terms that are WordNet hypernyms of the old meaning's terms separates generalization from specialization with AUC $0.79$, and the change in mean term valence \cite{Mohammad2025NRCVL} separates amelioration from pejoration with AUC $0.74$. Metaphor and metonymy are not separated reliably by any feature we tried (best AUC $0.68$). These change-type results are from a single seed of RoBERTa with sense bags.

\section{Discussion}
\label{sec:discussion}

The results support a stronger claim than ``sparse is competitive''. On the controlled comparison with XL-LEXEME, a shared backbone, LexSPLADE is better on English \ac{wic}, much better on cross-lemma pairs, better on multilingual MCL-WiC after brief continued training, and better on human sense clusters; its vocabulary dimensions carry more taxonomic structure; and the words it exposes are the ones that move it. The price of interpretability shows up in two places only: XL-WiC, where XL-LEXEME has in-language training data that LexSPLADE lacks, and \ac{apd}-scored change.

Several of the remaining weaknesses are visible \emph{because} the representation is legible. RoBERTa's cross-lemma deficit is a deficit in shared vocabulary between synonyms, and adding WordNet bags addresses it directly, with gains that can be read off as shared terms. The defining-vocabulary result shows that the expressive burden of a sense representation can be carried by a fixed, human-designed set of $2$k words. Two senses then differ not only in vector geometry but in the words that activate them, which turns an uninterpretable statement of change into a semantic one.

\section{Conclusion}
\label{sec:conclusion}

We presented LexSPLADE, a sparse, vocabulary-grounded representation of words in context. Target-span pooling, sum-pooling, a non-lexical mask, per-token logit centring and a decorrelation prior make it trainable on four backbones, on which it matches or exceeds the dense state of the art on \ac{wic} benchmarks; its output can be confined to a defining vocabulary at small cost; and lexical-relational supervision through WordNet bags improves the cross-lemma judgements that synset construction requires. Its dimensions encode taxonomy and are causally tied to its judgements, and sense inventories induced from them track human sense clusters and graded semantic change. Models are released on the Hugging Face Hub.

\section*{Limitations}
\label{sec:limitations}

\paragraph{Mostly English.} Training data is English, apart from the continued multilingual run, and all analyses of \Cref{sec:interp,sec:change} are English. For multilingual vocabularies a dimension may name a sub-word piece rather than a word, which weakens the reading of the output; our probes use only words that are single tokens in every model.

\paragraph{Training data.} All models share one English pool of same-lemma pairs, partly silver-standard. XL-LEXEME was trained on different and larger data, so the comparisons of \Cref{tab:backbones,tab:multilingual} are not controlled for data; the XLM-R-large rows control the backbone only.

\paragraph{Interpretability is tested, not verified by people.} The taxonomic probe and the insertion test establish that the active words carry structure and are causally used. We have not run a human study of whether readers recover a sense from its top terms, and the LLM judge of the natural-sentence follow-up was checked by the authors, not by independent annotators ($7$--$9\%$ of its ``same sense'' verdicts were wrong, at similar rates for attack and random words).

\paragraph{Sparsity is a setting.} We fix the FLOPS weight at $10^{-3}$ and do not report a curve relating active dimensions to accuracy. The sense bags make vectors two to five times sparser, which concentrates relations in the top terms; probe gains read off the top $50$ words partly reflect that concentration.

\paragraph{Change detection.} The DWUG comparison covers $46$ words in one language, and the clustering cut is a granularity setting: claims read off the \emph{number} of induced senses depend on it. Broadening and narrowing are not captured by sense clustering at all.


\bibliography{anthology,custom}

\clearpage
\appendix
\input{appendix}

\end{document}

%% file: appendix.tex
\section{Lexical Insensitivity in Dense Encoders}
\label{app:formalism}

Target-span pooling (\Cref{sec:method}) is motivated by the observation that dense token encoders adapted to \ac{wic} do not reliably encode lexical information at the marked position; we restate the formalization of \citet{Sa2025LANELA}.

Let $f : (S, i) \mapsto \mathbf{R}^d$ denote a token encoder, where $S = (t_1, \dots, t_n)$ is a sentence and $i$ is the index of a marked target token. A faithful lexical encoder should vary with the target position, since different tokens in the same sentence carry different lexical content, and that variation should be commensurate with the variation across sentences for a fixed lexeme. Contemporary encoders fail both: $f$ approximately factors through the sentence alone, so that there exists a sentence-level map $\varphi: S \mapsto \mathbf{R}^d$ and a residual $\varepsilon$ with
$$f(S, i) = \varphi(S) + \varepsilon(S, i),$$
$$\mathbf{E}_{S,i}\|\varepsilon(S,i)\| \ll \mathbf{E}_{S \neq S'}\|\varphi(S) - \varphi(S')\|.$$
Up to small noise, $f(S, i) \approx f(S, j)$ whenever $i, j$ index distinct positions within the same $S$.

\begin{figure}[h]
    \centering
    \includegraphics[width=\linewidth]{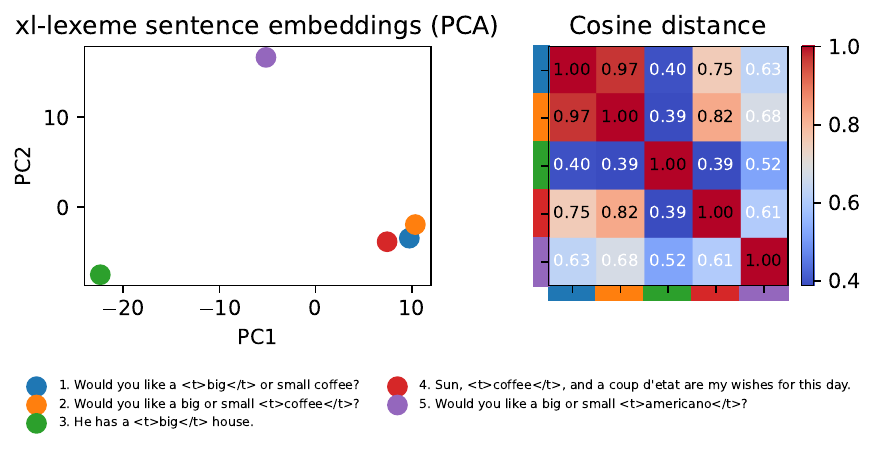}
    \caption{Left: principal-component decomposition of XL-LEXEME vectors. Right: cosine distance matrix between the same inputs.}
    \label{fig:insensitivity}
\end{figure}

\Cref{fig:insensitivity} illustrates this for XL-LEXEME. We encode contextual synonyms, the same sentence with different words marked, and different sentences sharing a meaning. Context carries the dominant weight: identical senses in different contexts, and identical contexts with synonyms substituted, are \emph{less} similar than different words marked in a shared context.

\section{Negative Results}
\label{app:negative}

All differences below are paired by seed against the corresponding run of \Cref{tab:backbones}, as \ac{ap} on MCL-WiC test / cross-lemma.

\paragraph{Hard negatives.} We generated adversarial negatives in the text: the marker pair is moved to every other span of the anchor sentence with the same number of words, and the variant most similar to the original marking above $0.8$ that is not a synonym of the target becomes a negative. On RoBERTa over three seeds the change is $+0.07$ / $+0.15$, with cross-lemma gains on two seeds reversed on the third. An earlier token-level generator on BERT gave the same verdict. Hard negatives are not part of the final recipe.

\paragraph{Subword variants.} Replacing input tokens by alternative segmentations of the same word (probability $0.1$) changed RoBERTa by $+0.13$ / $-1.54$ (one seed). An auxiliary encoder over sampled segmentations, cross-attended after the first layer, gave $+0.28$ / $-0.21$ over three seeds: a small gain on MCL-WiC test offset on cross-lemma.

\paragraph{ModernBERT-large.} At every learning rate ($10^{-5}$, $2\times10^{-5}$) and centring value ($z \in [1, 2]$) we tried, the loss stayed flat and development \ac{ap} never rose above its first-epoch value (about $61$); the two full runs reached $61.6$ and $62.0$ test \ac{ap}. We did not investigate the cause further.

\section{SemEval-2020 Graded Change}
\label{app:semeval}

\begin{table}[h]
\centering
\small
\begin{tabular}{lcc}
\toprule
\textbf{Model / measure} & \textbf{All} ($37$) & \textbf{Held-out} ($22$) \\
\midrule
\multicolumn{3}{l}{\emph{Reported by \citet{cassotti-etal-2023-xl}}} \\
Best SemEval-2020 system & .422 & -- \\
Cross-encoder & .752 & -- \\
XL-LEXEME & .757 & -- \\
\midrule
\multicolumn{3}{l}{\emph{Our harness, identical samples}} \\
XL-LEXEME + \ac{apd} & .762 & .786 \\
LexSPLADE BERT + \ac{apd} & .729 & .693 \\
LexSPLADE BERT + \ac{jsd} & \textbf{.783} & .747 \\
\bottomrule
\end{tabular}
\caption{SemEval-2020 Task~1, Subtask~2, English: Spearman with gold graded change. \emph{Held-out} excludes the $15$ targets whose lemmas appear in DWUG, on which the clustering cut was chosen.}
\label{tab:semeval}
\end{table}

We also score the SemEval-2020 English graded-change task \cite{Schlechtweg2020Semeval}, following the protocol of \citet{cassotti-etal-2023-xl}: $200$ usages per period from the lemmatized CCOHA corpora, resampled ten times. Our harness reproduces XL-LEXEME's reported \ac{apd} result ($.762$ vs $.757$). These runs use an earlier BERT LexSPLADE checkpoint, trained on the same pool with a stop-word penalty instead of the non-lexical mask, and a fixed cut of $0.6$. \ac{jsd} over induced senses exceeds \ac{apd} on the same vectors ($.783$ vs $.729$). The comparison of \ac{jsd} across models is confounded by the cut: XL-LEXEME's distances live on a different scale, its \ac{jsd} is $.40$ at $0.6$ and $.86$ at $0.4$, and choosing either after the fact would be selection on the test set. We therefore read this benchmark as evidence for sense-based scoring on a given representation, not as a ranking of representations; \Cref{tab:dwug}, where the cut is chosen leave-one-word-out per model, is the controlled comparison.

\section{Qualitative Examples}
\label{app:qualitative}

\begin{figure}[h]
    \centering
    \includegraphics[width=\linewidth]{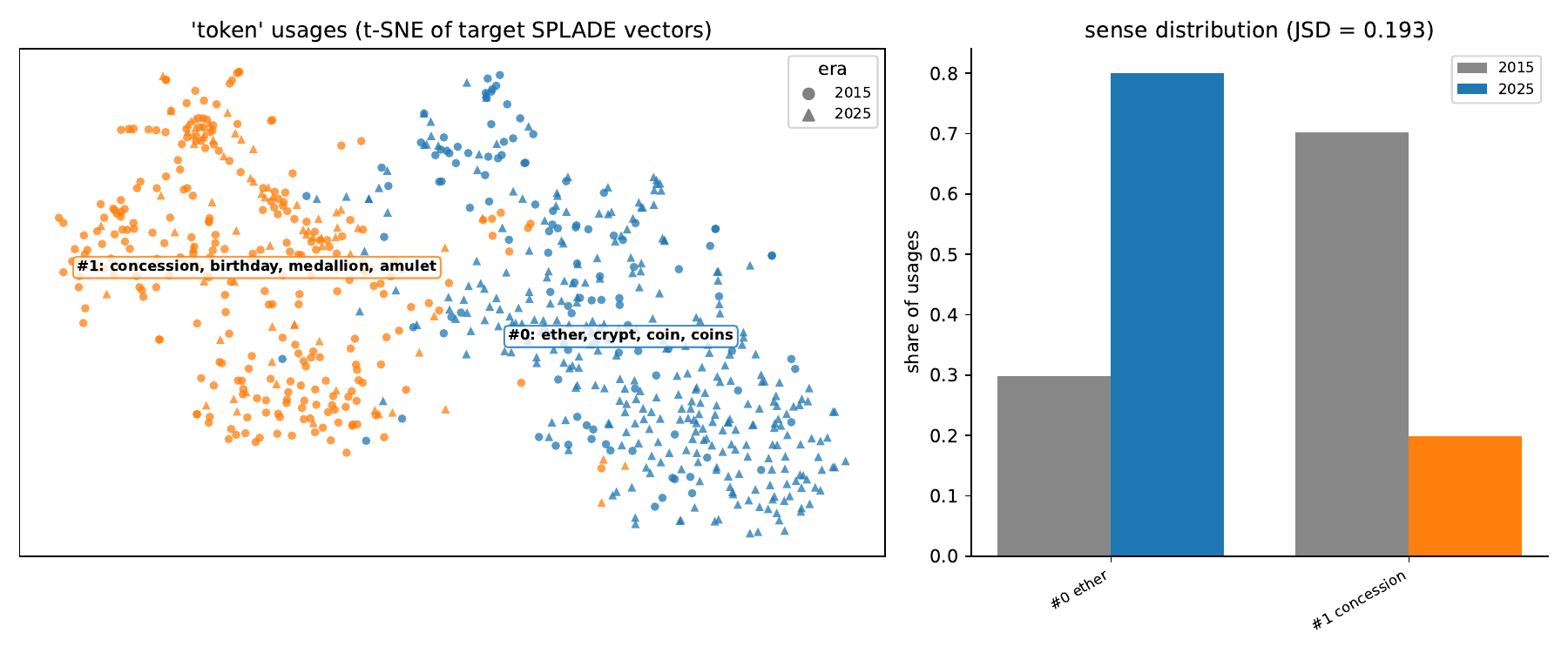}
    \caption{Induced senses of \emph{token} in the 2015 and 2025 crawls of FineWeb-edu, labelled with each centroid's top terms (t-SNE projection).}
    \label{fig:token}
\end{figure}

\begin{figure}[h]
    \centering
    \includegraphics[width=\linewidth]{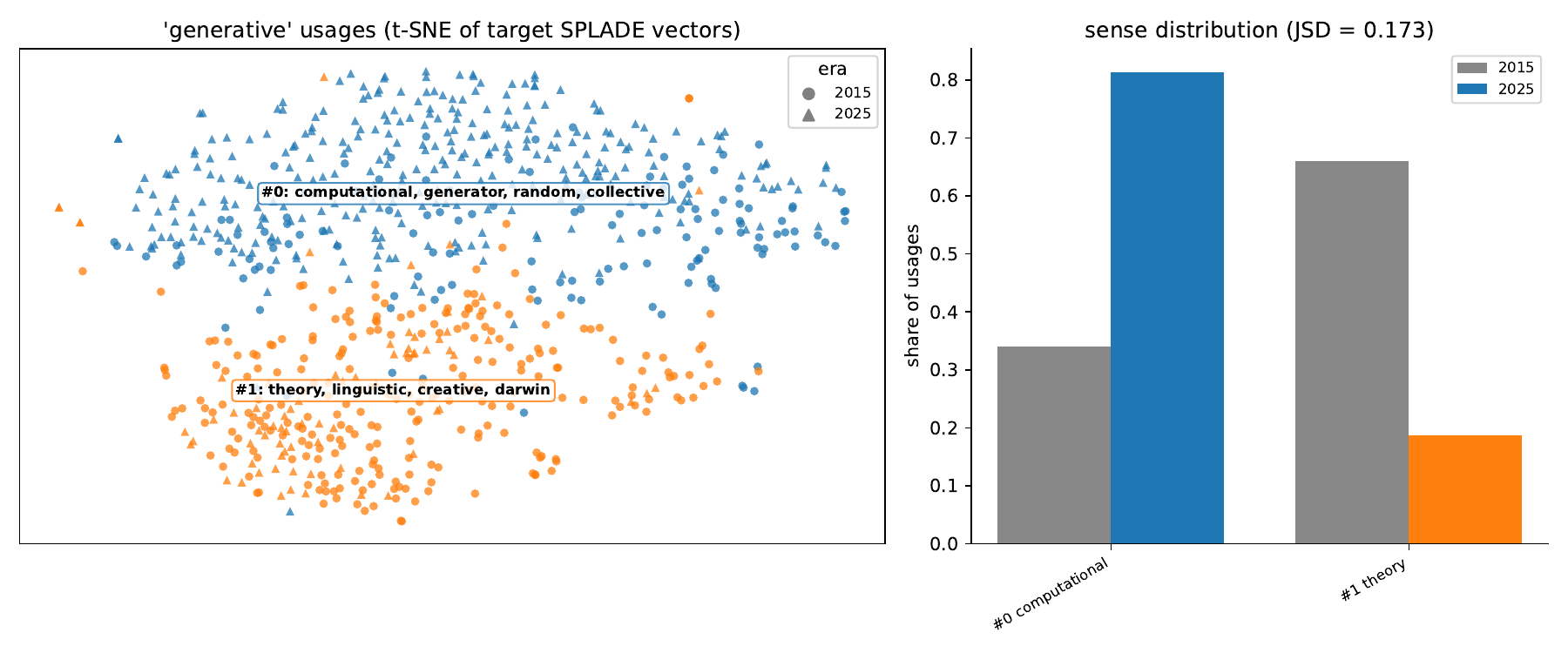}
    \caption{Induced senses of \emph{generative}, as in \Cref{fig:token}.}
    \label{fig:generative}
\end{figure}

\Cref{fig:token,fig:generative} apply the pipeline of \Cref{sec:change} to two crawls of FineWeb-edu \cite{penedo2024fineweb}, from 2015 and 2025, using an earlier BERT checkpoint. Usages are projected to two dimensions with t-SNE \cite{vandermaaten2008tsne} for display only; clustering is done on the sparse vectors. \emph{Token} splits into a physical-sign and a cryptocurrency sense, with the dominant sense changing between crawls; the dominant sense of \emph{generative} moves from linguistic theory to computational models. These are illustrations, not validated against annotated change.

\section{Data}
\label{app:datasets}

\begin{table}[h]
\centering
\small
\begin{tabular}{llr}
\toprule
\textbf{Set} & \textbf{Use} & \textbf{Pairs} \\
\midrule
MCL-WiC en train + silver & train & 31,914 \\
MCL-WiC en dev & selection & 1,000 \\
MCL-WiC en test & test & 1,000 \\
MCL-WiC multilingual test & test & $8 \times 1{,}000$ \\
Cross-lemma (SemCor) & test & 992 \\
XL-WiC test & test & 12 languages \\
WordNet example usages & sense bags & 31,424 \\
\quad probe synsets held out & sense bags & 21,887 \\
\bottomrule
\end{tabular}
\caption{Data used in this paper.}
\label{tab:data}
\end{table}

\Cref{tab:data} lists the data. Sense-bag usages whose sentence occurs in any development or test set are removed. WordNet example sentences are also the source of the WordNet probes of \Cref{sec:interp}, so the held-out bag set removes every probe synset, both as a target and as a negative; the plain XLM-R models used for the probes are not trained on bags. MCL-WiC and XL-WiC retain their original CC BY-NC 4.0 licences; the change-type data of \citet{cassotti-etal-2024-using} is CC BY 4.0.

\section{Compute}
\label{app:compute}

Full fine-tuning runs of the large backbones and LoRA runs of XLM-R XL use a single GPU, bf16 and gradient checkpointing; an XLM-R XL LoRA run takes $4$ to $6$ hours. Applying the \ac{mlm} head to the target span only keeps memory independent of the input length times the vocabulary size.

\section{Use of AI}
We use AI as a code assistant and as a writing assistant, for improving grammar and readability.